# DOMAIN ROBUST, FAST, AND COMPACT NEURAL LANGUAGE MODELS

*Alexander Gerstenberger[1], Kazuki Irie[1], Pavel Golik[2], Eugen Beck[1,2], Hermann Ney[1,2]*

[1]Human Language Technology and Pattern Recognition Group, Computer Science Department
RWTH Aachen University, 52074 Aachen, Germany
[2]AppTek GmbH, 52062 Aachen, Germany
alexander.gerstenberger@rwth-aachen.de, {irie, beck, ney}@cs.rwth-aachen.de, pgolik@apptek.com

## ABSTRACT

We propose training methods for building neural language models on a large scale multi-domain dataset, which are not only domain robust, but reasonable in model size and fast for evaluation. We combine knowledge distillation from pre-trained domain expert language models with the noise contrastive estimation (NCE) loss. Knowledge distillation allows to train a single student model which is both compact and domain robust, while the use of NCE loss makes the model self-normalized, which enables fast evaluation. We conduct experiments on our in-house English multi-domain speech recognition dataset. The resulting student model is of the size of one expert, while it gives similar perplexities as the teacher models on their expert domain; the model is self-normalized, allowing for 30% faster first pass decoding than the naive models which require the full softmax computation, and finally it gives improvements of more than 8% relative in terms of word error rate over a large multi-domain 4-gram count model trained on more than 10 B words.

## 1. INTRODUCTION

Neural network language models [1], such as long short-term memory (LSTM) [2] recurrent neural networks (RNNs) [3, 4] or Transformers [5–7], have been shown to consistently outperform the n-gram language models and give large improvements for automatic speech recognition. However, such improvements are not obtained for free; they are results of careful tuning of the model hyper-parameters. In practice, for large scale tasks (with more than a few billion-word training text) containing sub-corpora with multiple domains, it is not straightforward to obtain a good neural language model [8]. First, the model size must be increased for a large amount of data. This slows down the training and tuning process which is crucial for obtaining a good neural language model. Second, the diversity in the data requires some extra effort in modeling [9, 10] for building a robust model, in contrast to n-gram language models for which such a diversity can be simply leveraged by static or Bayesian interpolation [11, 12].

In this work, we aim at building neural language models (LMs) on a large scale multi-domain dataset, which are not only domain robust (no need for domain label at test time), but reasonable in terms of model size, and fast for evaluation. To achieve this goal, we combine knowledge distillation (KD) [13–15] using pre-trained domain expert models together with the noise contrastive estimation [16–19] loss. We conduct our experiments on our in-house multi-domain AppTek speech recognition dataset which disposes about 10 B words (from which we selected 1.2 B for neural model training) for language model training. We demonstrate that our method effectively achieves a language model which is of the size of one expert, while it gives similar perplexities as the teacher models on their expert domain, and it is self-normalized. We implement our models using the TensorFlow [20] based open-source toolkit RETURNN [21][1].

## 2. RELATED WORK

Distributed training is a natural solution for dealing with large-scale multi-corpus data: [9] has constructed a domain robust neural language model as a large mixture of domain experts. An obvious downside of such an approach is the large size of the final model. In this work, instead of copying the whole domain experts parameters, we make use of knowledge distillation [13–15] to obtain a single student model which is both compact and domain robust. Distillation from domain experts for robust acoustic modeling has been investigated in [22]. In case of language modeling, distillation must be combined with an efficient softmax computation method: in previous work, [23] uses the word-class factorized output, while [24] uses the NCE. In this work, our primary goal is to use the NCE since it makes the model self-normalized, which is fast for evaluation, while we also compare it with the sampled softmax [25] variant. Our experiment also include knowledge transfer from powerful Transformer teacher models to a single domain robust LSTM student.

[1] If the paper is accepted, we will make config files available in https://github.com/rwth-i6/returnn-experiments/tree/master/2020-lm-domain-robust.

# 3. TRAINING METHOD

## 3.1. Knowledge distillation for large vocabulary LM

For knowledge distillation from a teacher $p_T(w|h)$ to a student language model $p_\theta(w|h)$ (where $\theta$ represent its trainable parameters) with a vocabulary $V$, we use the KD loss which computes for each history $h$ in the data:

$$\mathcal{L}_{\text{KD}}(h;\theta) = \sum_{w \in V} p_T(w|h) \log p_\theta(w|h) \tag{1}$$

In practice, this term is interpolated with the standard cross-entropy (CE) loss using an interpolation weight.

When large vocabulary word-level language models are trained using some method for avoiding the full softmax, the KD loss must also be adapted accordingly. We consider both NCE and sampled softmax methods. In both cases, we use a frequency sorted log-uniform distribution as the noise sampler in our experiments.

**Knowledge distillation using sampled softmax:** In the sampled softmax loss [25], the normalization term in the softmax is computed based on a subset of words sampled for each batch from a noise distribution. Therefore, we can directly obtain the KD loss by replacing $p_T(w|h)$ and $p_\theta(w|h)$ in Eq. (1) with the corresponding sampled softmax probabilities, making sure to use the same samples for teacher and student.

**Knowledge distillation using NCE:** While sampled softmax makes training faster than the full softmax, use of the NCE [16–18] loss allows both to train faster and to train self-normalized models (therefore, we would only have to compute the exponential of the logits at test time). The NCE loss trains the model to discriminate noise samples drawn from a noise distribution $q$ from true data by means of logistic regression. For knowledge distillation, we compute for each data point $(h, w)$:

$$\begin{aligned}
\mathcal{L}_{\text{KD-NCE}}(h, w; \theta) = {} & g_T(w, h) \log g_\theta(w, h) \\
& + \sum_{\tilde{w} \in D_q} (1 - g_T(\tilde{w}, h)) \log \left[1 - g_\theta(\tilde{w}, h)\right]
\end{aligned} \tag{2}$$

where $g_\theta(w, h) := \sigma(s_\theta(w, h) - \log q(w|h))$ with $s_\theta(w, h)$ the logits of the student (similarly $g_T(w, h)$ for the teacher), and $D_q$ is the set of words sampled from a noise distribution $q$. In order to obtain a self-normalized student model, the teacher models are also pre-trained using the NCE loss.

## 3.2. Knowledge distillation for domain robust modeling

We make use of distillation methods above for building a single, compact, domain robust model. The teacher model in our experiments is an interpolation of multiple neural language models trained on different sub-corpora of the dataset.

First of all, the target domain labels are specified in the development set. We can assign each training subset to a domain, by training a 4-gram count model on the subset and computing the interpolation weights (as shown in Sec 4.1).

We consider two methods for building the interpolated teacher model. First, we simply estimate a single set of interpolation weights for the teacher models based on their perplexity on the entire development set and use a static interpolated teacher model (**static teacher** approach). Alternatively, assuming that the development set is composed of multiple domain subsets (as is the case in our experiments), we can estimate target domain specific interpolation weights for each development subset and use these *domain conditional* weights to dynamically define the teacher depending on the domain of the training sequence (**domain conditional** approach) as in [22]. This results in a better teacher model which can potentially improve the student model through distillation.

# 4. EXPERIMENTAL SET-UPS

## 4.1. AppTek English multi-domain dataset

We conduct experiments on the AppTek English multi-corpora dataset. The LM training data consists of 33 subsets with domains including news, movie subtitles (entertainment), user generated content and sport, which comprises 10.2 B words in total with a vocabulary size of 250 K words. Our domain labels are *movies*, *news*, *social media*, *user generated content (UGC)* and *voice messages (MSG)*. These target domains are defined by the dev and eval datasets.

We first check which subsets of the training dataset are relevant to our target domains. To do that we train 4-gram Kneser-Ney LMs [26] on each subset of the training data. Then we linearly interpolate the models by using the interpolation weights optimized on every domain specific subset of the dev data. The optimized interpolation weights on each domain indicate the domain relevance of each training subset. Top-8 most relevant subsets are shown in Table 1.

Based on this analysis we assign news-04 as news expert `News` and ent-04 as movies expert `Movie`, in total 1.2 B words. We pre-train separate teacher models on each of the two datasets [2] as **experts** for the corresponding domain.

## 4.2. Model architectures

We pre-train our teacher models using LSTM and Transformer models. Deep Transformer models have recently shown good performance on a variety of LM datasets, outperforming the state-of-the-art LSTM models. However, Transformer LMs require more memory for evaluation due to the self-attention. For distillation, a student LSTM model can benefit from Transformer teachers, which would potentially allow us to make use of the good performance of Transformer models, while obtaining more memory efficient LSTM models for evaluation.

[2] Ideally, we should first train a single background model on the whole data and fine-tune that model to the two domain subsets separately to obtain the expert models as in [9]. In this work, expert models are only trained on the subset, which could scale better when each domain subset is large.

**Table 1**. *Interpolation weights (scaled by factor 100) for 4-gram LMs. We removed values smaller than $10^{-2}$. We show 8 most relevant subsets out of 33. #Running words in million.*

| Train | # Run. | Development sets | | | | | |
| --- | --- | --- | --- | --- | --- | --- | --- |
| subset | words | All | Movies | News | Social | UGC | MSG |
| news-01 | 93 | 2.0 | - | **10.8** | 0.2 | 0.1 | - |
| ent-01 | 94 | 5.2 | 3.7 | 3.1 | **13.7** | **13.5** | 6.9 |
| ent-02 | 174 | 7.3 | **12.7** | 1.2 | 2.1 | 3.7 | **11.4** |
| news-02 | 18 | 2.7 | - | 6.2 | 1.9 | 2.0 | 0.4 |
| news-03 | 2,960 | 3.7 | 1.0 | **6.3** | 0.9 | 4.6 | 3.0 |
| ent-03 | 651 | **15.9** | **23.3** | 3.1 | **21.5** | **20.0** | **14.8** |
| ent-04 | 469 | **22.8** | **48.1** | 1.1 | **28.2** | **27.0** | **20.7** |
| news-04 | 730 | **27.6** | 4.2 | **56.7** | 4.4 | 12.4 | 9.9 |

Our baseline language models, for both experts and the students, are two LSTM layers with 2048 hidden units each, 128 embedding dimension, which amounts to 600 M parameters given the vocabulary of size 250 K. This model size is our budget to have reasonable training time.

For the Transformer models we use 128 embedding dimension, 32 layers, 2048 feed-forward dimension, 768 residual dimension and 16 attention heads, which amounts to 400 M parameters. Following [7] we tie the query, key, value and residual dimensions.

We use the frequency sorted log-uniform distribution to sample 8192 and 1024 negative samples respectively for sampled softmax [25] and NCE [16]. We share the noise samples within the same batch. For NCE we set the constant normalization term to one and initialize the bias of the softmax layer to $-\log(V)$[3], following [27], which makes the model initially self-normalized. We found this to be crucial for training model with the NCE loss to match performance of models trained with the full softmax. All of our models are trained on a single NVIDIA Tesla V100 16GB GPU.

## 5. TEXT BASED EXPERIMENTS

### 5.1. Results for sampled softmax based KD

The results for the sampled softmax case are shown in Table 2. All models are trained for 6 epochs until convergence. Our KD loss scale is set to $0.5$, for which we achieved the best results. The top part of the table compares the expert LSTM models with the 4-gram models trained only on the corresponding subset.

The middle part of Table 2 shows the perplexity of the teacher model which is the interpolation between `News` and `Movie` LSTM models. While the model using the interpolation optimized on the whole dev set (All) does not outperform the individual expert model on their expert domain, the interpolated model using the weights optimized on each subset gives slight improvements over the expert models.

[3] We scaled this value by $1.5$. We found this to improve the model performance and convergence speed in our experiments on this dataset.

For knowledge distillation, the student model (*KD student*) outperforms the teacher on all domains except movies; on news, 7.4% rel. improvement is obtained. This is not the case for the domain conditioned KD (*w/ DC weight*). The relative improvement gained by domain optimization does not carry over to the student performance [4].

**Table 2**. *Perplexities for **sampled softmax** case. DC weight indicates domain conditional weights for interpolation (Interpol.) and knowledge distillation (KD) teacher models.*

| Train dataset | Model | Development perplexity | | | | | |
| --- | --- | --- | --- | --- | --- | --- | --- |
| | | All | Movie | News | Social | UGC | MSG |
| `News` | 4-gram | 155.5 | 186.7 | 103.0 | 158.9 | 174.4 | 187.2 |
| | LSTM | 100.0 | 123.0 | 65.7 | 103.1 | 96.5 | 131.5 |
| `Movie` | 4-gram | 150.4 | 99.1 | 246.2 | 110.5 | 134.6 | 154.5 |
| | LSTM | 104.4 | 79.2 | 134.9 | 149.7 | 83.8 | 118.4 |
| LSTM Interpol. | | 78.7 | 79.4 | 69.0 | 75.3 | 74.7 | 95.4 |
| w/ DC weight | | | **75.7** | 63.0 | 74.4 | 74.2 | 94.9 |
| LSTM student | | **75.0** | 76.5 | 63.9 | **72.6** | **71.3** | **92.5** |
| w/ DC weight | | 75.2 | 77.5 | **62.3** | 73.9 | 71.7 | 94.3 |

### 5.2. Results for NCE based KD

The (normalized) perplexities for the NCE experiments are shown in Table 3. While we obtain slightly better perplexities compared with the sampled softmax variants (Sec 5.1), the overall observations are similar: The student model outperform the expert models but the domain conditional KD does not give extra gain in performance.

We will therefore use the student trained with the static teacher (*KD student*) for ASR experiment. The variance of the log normalization term for the model is 0.153 and the mean value is -0.034, which is acceptably self-normalized[5]. For comparison, in the sampled softmax case the variance is 1.29 and mean 18.37.

**Table 3**. *Perplexities on the dev set for **NCE** case. Again, DC weight indicates domain conditional weights for interpolation (Interpol.) and knowledge distillation (KD) teacher models.*

| Train dataset | Model | Development perplexity | | | | | |
| --- | --- | --- | --- | --- | --- | --- | --- |
| | | All | Movie | News | Social | UGC | MSG |
| `News` | 4-gram | 155.5 | 186.7 | 103.0 | 158.9 | 174.4 | 187.2 |
| | LSTM | 100.7 | 126.5 | 65.3 | 103.9 | 96.9 | 131.6 |
| `Movie` | 4-gram | 150.4 | 99.1 | 246.2 | 110.5 | 134.6 | 154.5 |
| | LSTM | 103.7 | 77.6 | 149.0 | 82.5 | 80.4 | 117.5 |
| LSTM Interpol. | | 77.1 | 77.5 | 68.0 | 73.8 | 72.1 | 94.0 |
| w/ DC weight | | | **74.0** | **62.1** | 72.6 | 71.6 | 93.7 |
| LSTM student | | **75.0** | 76.2 | 65.0 | **72.5** | **70.4** | **91.6** |
| w/ DC weight | | 75.1 | 76.6 | 63.3 | 72.7 | 71.4 | 93.7 |

[4] We note that the word frequency used in the sampler is computed on the whole training set. Using domain specific sampling distributions might lead to different conclusions.

[5] Following [28], we can also correct the logits by subtracting the mean. For unnormalized LM scores we then get 75.0 on dev and 92.1 on eval with correction, compared with 77.6 and 95.3 respectively without correction.

**Can we reduce the student model size?** In addition, we investigate the possibility to reduce the student model size. Table 4 shows the results for student models with LSTM size of 1024 and 512 instead of 2048, as well as a model with a bottle neck layer before the softmax [29]. The bottleneck approach works best in our experiments, achieving a compression rate of 5.7 while showing only up to 4.4% degradation compared to the domain optimized teacher.

**Table 4**. *Perplexities for small students in the NCE DC case. **hidden** denotes the LSTM dimension and **bn-dim** dimension of an additional linear bottleneck layer before softmax.*

| hidden dim | bn-dim | #Param. [M] | Development perplexity | | | | | |
|---|---|---|---|---|---|---|---|---|
| | | | All | Movie | News | Social | UGC | MSG |
| 2048 | - | 600 | **75.1** | **76.6** | **63.3** | **72.7** | **71.4** | 93.7 |
| | 512 | 212 | 75.5 | 77.4 | 63.9 | 74.1 | 72.1 | **93.0** |
| 1024 | - | 300 | 81.5 | 82.1 | 70.9 | 79.4 | 79.0 | 99.2 |
| 512 | | 163 | 91.0 | 90.4 | 80.4 | 85.6 | 90.4 | 107.4 |

### 5.3. Transformer teachers for an LSTM student

Finally, Table 5 shows the results for Transformer teachers and an LSTM student. The Transformer teacher model gives 69.4 perplexity which is 12% rel. improvements over the LSTM teacher. While we already observe promising results, the training is currently still in progress; The models have been trained so far for 2.7 epochs out of 4 which is needed for convergence. At this epoch, the perplexities for the students in Table 5 are better than those trained with LSTM teachers. We will update these numbers for the final version.

**Table 5**. *Sampled softmax KD using **Transformer** teacher.*

| Train dataset | Model | Development perplexity | | | | | |
|---|---|---|---|---|---|---|---|
| | | All | Movie | News | Social | UGC | MSG |
| `News` | 4-gram | 155.5 | 186.7 | 103.0 | 158.9 | 174.4 | 187.2 |
| | Trafo | 91.1 | 118.8 | 55.3 | 92.1 | 86.0 | 124.7 |
| `Movie` | 4-gram | 150.4 | 99.1 | 246.2 | 110.5 | 134.6 | 154.5 |
| | Trafo | 95.2 | 74.2 | 131.6 | 74.5 | 73.2 | 106.0 |
| Trafo Interpol. | | **69.4** | 73.1 | 56.8 | 65.8 | 63.8 | 88.2 |
| w/ DC weight | | | **70.1** | **52.0** | **65.1** | **63.5** | **87.8** |
| LSTM student | | 75.1 | 76.7 | 64.6 | 71.3 | 70.5 | 92.5 |
| w/ DC weight | | 75.1 | 77.5 | 62.1 | 72.6 | 72.0 | 94.0 |

## 6. ASR EXPERIMENTS

### 6.1. Baseline system

In this set of experiments, our acoustic model (AM) is based on the hybrid approach [30]. The HMM state tying schema was estimated following a phonetic decision tree approach [31], resulting in 5K tied states. The acoustic model is a compact bi-directional neural network with four layers with 512 LSTM cells [2] per layer and per direction. We trained the AM on 80-dimensional MFCC features extracted from a very large collection of various recordings from the broadcast news and media as well as entertainment domains. The training makes use of the common optimization methods like Adam with Nesterov momentum, dropout and epoch based exponential learning rate scheduling. As before, we use RETURNN for the acoustic training.

The decoding is carried out with the RASR toolkit [32, 33]. The recognition lexicon contains 250 K words and a baseline 4-gram LM is used to extract lattices. In contrast to popular benchmark sets like Hub5 2000 or LibriSpeech, no manual segmentation is available and we apply an automatic speech activity detection to break the long audio recordings into utterances. Each utterance then is processed in isolation.

### 6.2. ASR results

We carry out first pass decoding [34] experiments using our student models trained with NCE. Table 6 summarizes the results. We evaluate both decodings using normalized and unnormalized language model scores. In both cases, we obtain improvements of up to 7-8% relative in WER over our 4-gram baseline LM trained on all text data. This confirms that we do not need the full softmax computation at evaluation time for our NCE models. The system which uses the unnormalized scores runs 30% faster. Only looking at the time for the language model score computation shows a speedup of 40%.

**Table 6**. *WERs (%) for first pass recognition experiments using NCE student models. **Normalized** refers to the use of full softmax.*

| LM | Train data | Normalized | Dev | | Test | |
|---|---|---|---|---|---|---|
| | | | PPL | WER | PPL | WER |
| 4-gram | 10.2B | Yes | 108.7 | 19.0 | 119.7 | 21.8 |
| NCE-LSTM | 1.2B | | **75.0** | **17.5** | **91.8** | **20.5** |
| | | No | 77.6 | 17.6 | 95.3 | **20.5** |

## 7. CONCLUSION

We presented training methods for domain robust LSTM language models on a large multi domain-corpus, which successfully combines knowledge distillation from pre-trained domain LMs and NCE loss. We compressed the large ensemble of domain experts into a single model, resulting in a compression rate of 5.7, while maintaining similar perplexities of the teacher, and being self-normalized. We achieved up to 8% improvement in WER over a strong 4-gram baseline LM for our ASR system. In the future, we will explore how to extend this method for new target domains or additional training data; aiming for an incremental life long learning algorithm.

## 8. ACKNOWLEDGEMENT

We thank Tobias Menne for help with the baseline ASR system. This work has received funding from the European Research Council (ERC) under the European Unions Horizon 2020 research and innovation programme (grant agreement No 694537, project SEQCLAS) and from a Google Focused Award. The work reflects only the authors views and none of the funding parties is responsible for any use that may be made of the information it contains. Experiments were partially performed with computing resources granted by RWTH Aachen under project nova0003.